\documentclass[11pt,a4paper]{article}

\usepackage[margin=1in]{geometry}
\usepackage[T1]{fontenc}
\usepackage[utf8]{inputenc}
\usepackage{amsmath}
\usepackage{libertine}
\usepackage[libertine]{newtxmath}
\usepackage{microtype}
\usepackage{setspace}
\usepackage{booktabs}
\usepackage{tabularx}
\usepackage{array}
\usepackage{multirow}
\usepackage{enumitem}
\setlist{topsep=4pt, itemsep=2.5pt, parsep=0pt, leftmargin=1.5em}

\usepackage{graphicx}
\usepackage[dvipsnames,svgnames,table]{xcolor}
\usepackage{tikz}
\usetikzlibrary{arrows.meta,positioning,shapes.geometric,fit,backgrounds,calc,decorations.pathreplacing}
\usepackage{pgfplots}
\pgfplotsset{compat=1.18}
\usepackage{caption}
\usepackage{subcaption}

\usepackage[most]{tcolorbox}

\usepackage[numbers,sort&compress]{natbib}
\usepackage[colorlinks=true,linkcolor=NavyBlue,citecolor=NavyBlue,urlcolor=NavyBlue]{hyperref}
\tcbuselibrary{breakable}

\definecolor{OrendaBlue}{RGB}{24, 78, 119}
\definecolor{OrendaTeal}{RGB}{30, 129, 134}
\definecolor{OrendaAmber}{RGB}{194, 118, 22}
\definecolor{OrendaCoral}{RGB}{186, 62, 54}
\definecolor{OrendaSlate}{RGB}{71, 85, 105}
\definecolor{OrendaBg}{RGB}{245, 248, 251}
\definecolor{OrendaBorder}{RGB}{203, 213, 225}

\newtcolorbox{invariantbox}[1][]{
  enhanced,
  colback=OrendaBg,
  colframe=OrendaBlue,
  coltitle=white,
  fonttitle=\sffamily\bfseries\small,
    fontupper=\small,
  boxrule=0.8pt,
  arc=3pt,
  left=8pt,right=8pt,top=6pt,bottom=6pt,
    before skip=14pt,after skip=6pt,
  title=#1
}

\newtcolorbox{insightbox}[1][]{
  enhanced,
  colback=white,
  colframe=OrendaTeal,
  leftrule=3pt,
  rightrule=0.4pt,
  toprule=0.4pt,
  bottomrule=0.4pt,
  arc=2pt,
  fonttitle=\sffamily\bfseries\small\color{OrendaTeal},
  coltitle=OrendaTeal,
  colbacktitle=OrendaBg,
  left=8pt,right=8pt,top=5pt,bottom=5pt,
  title=#1
}

\usepackage[nobottomtitles*]{titlesec}

\titleformat{\section}{\sffamily\large\bfseries\color{OrendaBlue}}{\thesection}{0.6em}{}
\titleformat{\subsection}{\sffamily\normalsize\bfseries\color{OrendaSlate}}{\thesubsection}{0.6em}{}
\titleformat{\subsubsection}{\sffamily\small\bfseries\color{OrendaSlate}}{\thesubsubsection}{0.5em}{}
\newcommand{\sys}{AstraBrain-Agent}
\newcommand{\cmark}{\textcolor{OrendaTeal}{\textbf{\checkmark}}}
\newcommand{\xmark}{\textcolor{OrendaCoral}{\textbf{$\times$}}}
\newcommand{\pmark}{\textcolor{OrendaAmber}{\textbf{$\triangle$}}}
\renewenvironment{abstract}{%
  \small
  \begin{center}%
    {\sffamily\bfseries\color{OrendaBlue} \abstractname\vspace{-0.5em}\vspace{0pt}}%
  \end{center}%
  \begin{quote}\setlength{\parindent}{0pt}%
}{%
  \end{quote}%
}

\title{\vspace{-3.0em}\sffamily\LARGE\bfseries\color{OrendaBlue} AstraBrain-Agent: Real-Time Agentic Robotics for Concurrent Human Interaction and Standing Roles}
\author{\sffamily Wei Wang\textsuperscript{1} \quad Xinchen Yu\textsuperscript{1} \quad Junchen Zhu\textsuperscript{1} \quad Chunze Lin\textsuperscript{1} \quad Qing Luan\textsuperscript{1} \quad Li Yi\textsuperscript{1,2}\\[0.35em]
{\normalfont\small \textsuperscript{1}Galbot, \textsuperscript{2}Tsinghua University}}
\date{}

\begin{document}

\maketitle
\vspace{-0.8em}

\begin{abstract}
Agentic robotics pairs foundation models with structured runtime harnesses to plan, invoke skills, and recover from failures without task-specific retraining. Existing systems typically target single-episode, object-centric manipulation with fixed goals and allow execution to pause during deliberation.
Robots with proactive \emph{standing roles} in open spaces shared with people must operate continuously as people come and go. Such roles include engaging passersby, welcoming customers at storefronts, and guiding visitors. The environment continues to change while the robot deliberates, and people may interrupt or revise their requests during execution. The robot must maintain autonomy across successive interactions.
We present \sys{}, a real-time agentic robotics architecture with a fault-isolated, dual-rate runtime harness governed by five explicit invariants. System~1 handles live spoken interaction and safety stops, while System~2 manages the role asynchronously. The runtime combines bounded event-sourced memory, causal ownership of outputs to prevent stale decisions from taking effect, and declarative skills with enforced guardrails. Its design is independent of the skill executor and supports reuse across robot embodiments. It also allows for future extensions, including manipulation policies and gated self-improvement.
We hold the foundation models fixed across comparisons to isolate the effects of the architecture. In extended on-robot runs, \sys{} operates stably, with no observed increase in foreground interaction latency during concurrent reasoning. We also conduct controlled ablations of self-action provenance and task guidance. Finally, we present a reproducible evaluation protocol that keeps the environment active during deliberation and uses a minimal-pair benchmark for proactive social interaction.
\end{abstract}

\vspace{1.5em}
\noindent\begin{minipage}{\linewidth}
\centering
\captionsetup{hypcap=false,labelfont={sf,bf},textfont=small}
\includegraphics[width=0.96\linewidth]{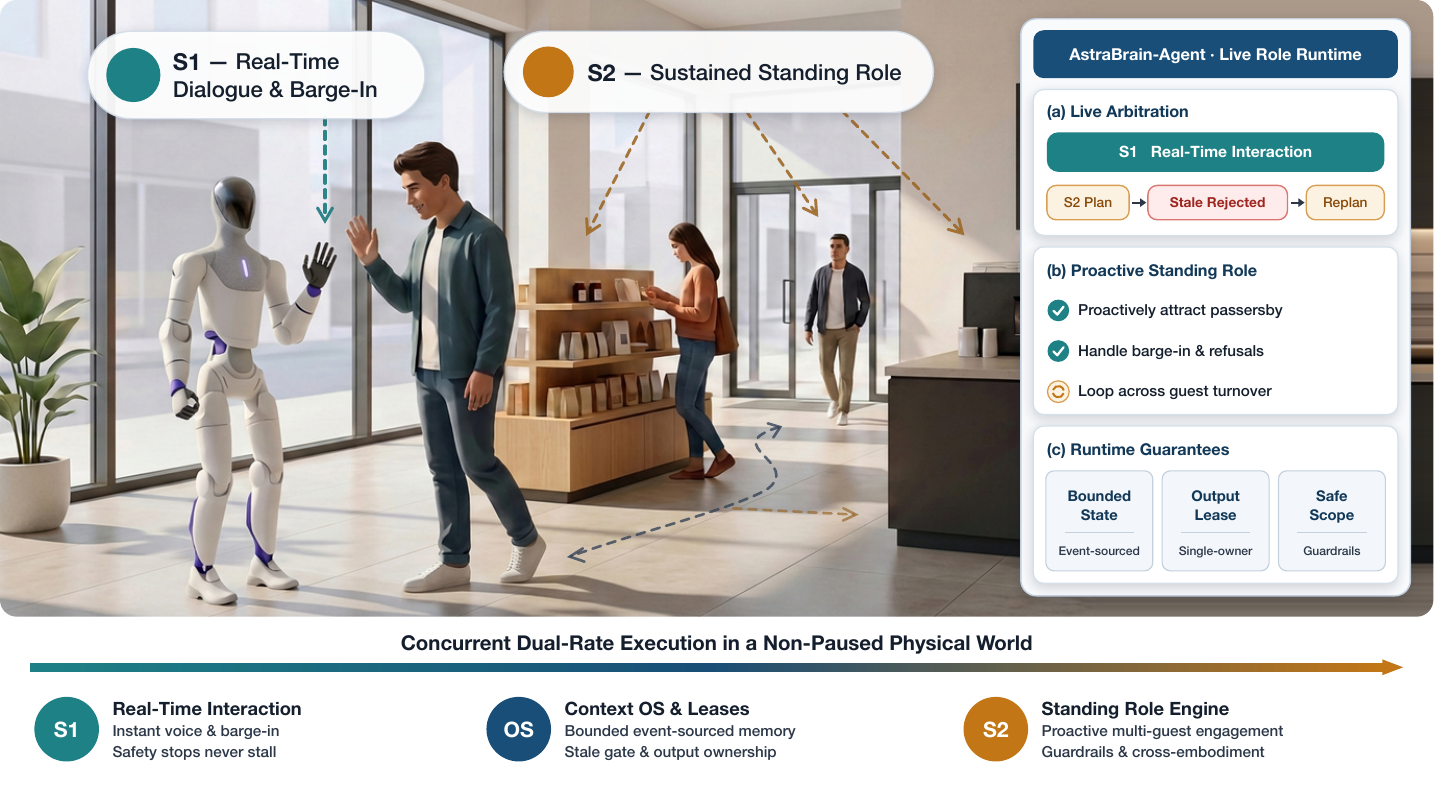}
\vspace{0.45em}
\captionof{figure}{\textbf{\sys{}: Real-time agentic robotics for concurrent human interaction and standing roles.} Unlike paused-world manipulation harnesses, \sys{} executes real-time spoken interaction (S1) concurrently with sustained proactive standing roles (S2)---continuously attracting passersby across guest turnover---governed by bounded event-sourced memory, revocable output leases, and runtime guardrails.}
\label{fig:paradigm}
\end{minipage}

\clearpage

\section{Introduction}
\label{sec:intro}

Foundation models are shifting robotics from task-specific controllers toward \emph{agentic robotics}. In these systems, general-purpose reasoning models use observations of the environment to orchestrate skills and tools, verify physical outcomes, and adapt online~\cite{grid2026envisioning,qin2026towards,ahn2022saycan,huang2023inner}.
Building on programmatic control~\cite{liang2023cap,singh2023progprompt,huang2023voxposer,huang2025rekep} and generalist visuomotor models~\cite{brohan2023rt2,kim2024openvla,black2025pi05,nvidia2025cosmos}, recent large-scale studies pair frozen vision-language models (VLMs) with structured runtime harnesses. These studies report performance gains on tasks that require memory or reasoning, as well as under distribution shifts, with the VLM weights held fixed~\cite{lai2026toward,zhang2026harnessvla,huang2026roboharness,gu2026harnesswam}.
These results identify the runtime harness as an important factor in robot performance.

Existing agentic robotics architectures and benchmarks typically focus on \emph{single-episode, object-centric manipulation}~\cite{zhou2025liberopro,chen2026robodojo,yang2026robotworld,yang2025embodiedbench}.
In tabletop and kitchen benchmarks, tasks typically begin with fixed instructions, run without concurrent human dialogue, and end with an environment reset.
Some simulation environments pause while the model deliberates for several seconds~\cite{grid2026envisioning}. Some systems also compile routine control offline into fixed closed-loop programs~\cite{lai2026toward}.

Proactive \emph{standing roles} in live human environments require the robot to remain active across successive interactions (Figure~\ref{fig:paradigm}).
These roles can involve Level~3 workflows and Level~4 sustained responsibilities~\cite{grid2026envisioning}. Examples include welcoming customers at a storefront, guiding visitors through a sequence of waypoints, relaying messages to arriving guests, and patrolling a facility.
People can speak to the robot or revise their goals while it is carrying out a task. The physical environment continues to change while the robot deliberates~\cite{xu2026rtsafe,lin2026mira}.

Sustaining autonomy under these conditions exposes three related systems challenges.
First, \emph{concurrency across timescales and fault isolation}. Live dialogue and safety stops require prompt responses, while a standing role can span hours. When interaction, safety, and deliberation share a synchronous loop~\cite{yao2023react}, slow deliberation can delay dialogue responses and safety stops. Delayed stops can increase collision risk~\cite{xu2026rtsafe}.
Second, \emph{decision staleness and output ownership}. During several seconds of deliberation, the observations that motivated a decision may become outdated. For example, a customer may place an order or decline assistance before the robot delivers a planned pitch. The runtime must also distinguish when an intent is generated, when it is accepted, and when speech playback begins. Conflating these events can lead to overlapping speech or cause the runtime to record an utterance before it is spoken~\cite{grid2026envisioning,navasardyan2026failbench}.
Third, \emph{bounded state over long periods of operation}. Over multi-hour shifts, retaining the full interaction history can cause memory use to grow without bound and increase processing latency. Without a record of how individual events changed the runtime state, it can also be difficult to reconstruct the state that informed an earlier decision~\cite{liang2026emem,banwasi2026messymem,dai2026robomme,wang2026regenharness,luo2026robolineage}.

We present \sys{}, a real-time agentic robotics architecture that sustains standing roles while interacting with people. Its three contributions are summarized below:
\begin{itemize}
    \item \textbf{A real-time architecture for standing-role agentic robotics (Section~\ref{sec:overview}).}
    We formalize the runtime requirements of standing roles in environments that remain active during deliberation. We introduce a fault-isolated, dual-rate architecture governed by five explicit invariants. System~1 handles live spoken interaction and safety stops, while System~2 manages the role asynchronously.

    \item \textbf{Runtime semantics for continuous operation (Sections~\ref{sec:primitives}--\ref{sec:extensibility}).}
    The runtime uses bounded event-sourced memory to maintain consistent state. It enforces causal ownership of outputs to prevent stale decisions from taking effect and applies guardrails when executing declarative skills. The runtime is independent of the skill executor and can be reused across robot embodiments. It also supports future extensions, including manipulation policies and gated self-improvement.

    \item \textbf{Evaluation in live environments with fixed foundation models (Section~\ref{sec:eval}).}
    We hold the foundation models fixed across comparisons to isolate the effects of the architecture. We report multi-hour experiments on edge hardware and in real-robot deployments, tracking memory use over time and measuring foreground interaction latency during concurrent reasoning. We also conduct controlled ablations of self-action provenance and task guidance and analyze failures observed during live deployment. Our reproducible evaluation protocol keeps the environment active during deliberation and uses a minimal-pair benchmark for proactive social interaction.
\end{itemize}
\section{System Overview and Design Invariants}
\label{sec:overview}

Classical autonomous robotics separated deliberation, sequencing, and reactive control in three-layer architectures~\cite{nilsson1984shakey,gat1998threelayer,colledanchise2018bt}.
Modern agentic robotics adapts this layering to systems built around foundation models~\cite{grid2026envisioning,qin2026towards}.
System~2 reasons about intent and verifies outcomes. System~1 provides reactive skills, and System~0 executes real-time body control. A high-rate monitor handles urgent events.

\begin{figure}[t]
\centering
\includegraphics[width=\linewidth]{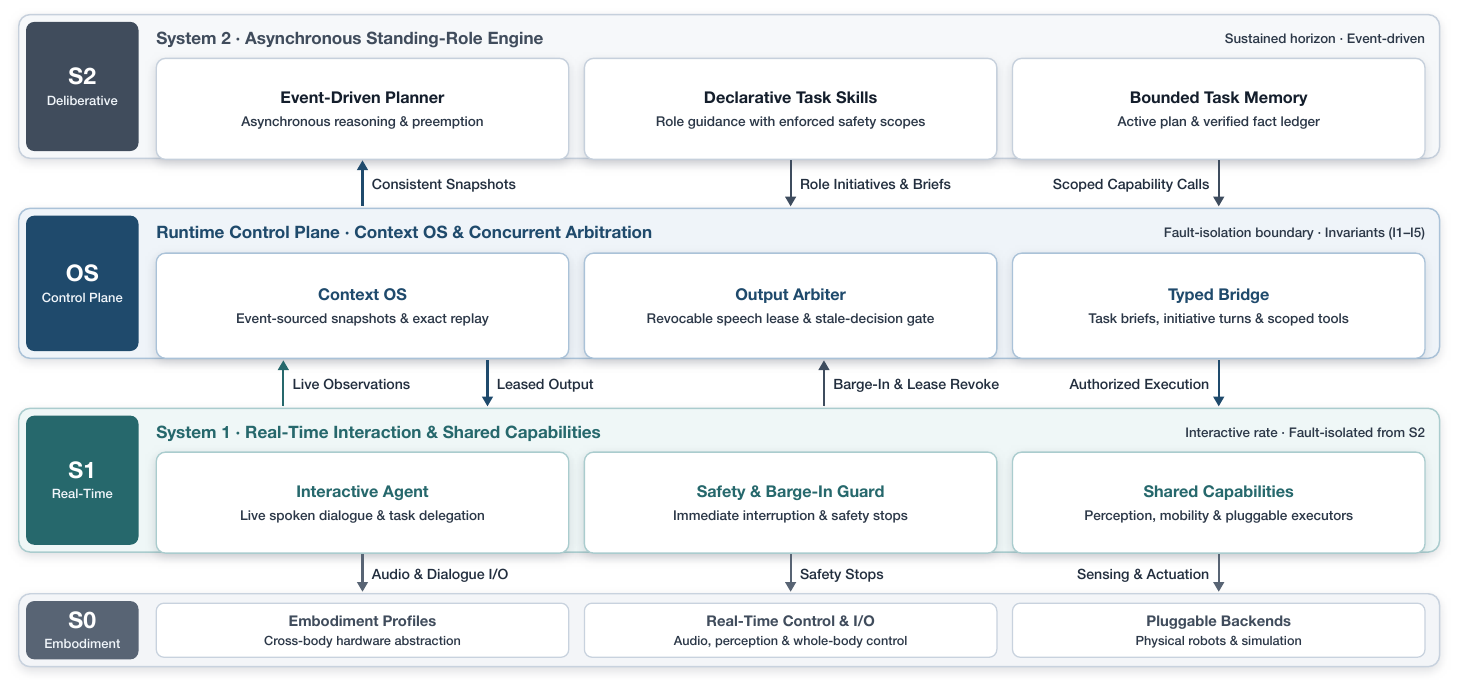}
\caption{\textbf{Architecture of \sys{}.} System~1 handles real-time multimodal interaction and safety stops. System~2 orchestrates standing roles asynchronously. The Runtime Control Plane provides fault isolation between the two layers. The layers communicate through narrow, typed interfaces mediated by Context~OS, the Output Arbiter, and the typed bridge.}
\label{fig:arch}
\end{figure}

\sys{} adapts this layered design to \emph{standing roles} that require concurrent human interaction (Figure~\ref{fig:arch}).
System~1 handles live multimodal interaction and safety stops. It combines an interruptible \textbf{Interaction Agent} with shared deterministic capabilities. The Interaction Agent runs at an interactive rate and can use real-time omni-modal models, streaming speech agents, or modular dialogue pipelines.
In System~2, an asynchronous, event-driven \textbf{Reasoner} manages sustained goals and orchestrates the robot's role.
The runtime architecture is independent of the choice of foundation model. Section~\ref{sec:eval} describes the models used in the evaluation.

\subsection{Comparison with Existing Robotic Agent Runtimes}
\label{sec:overview-contrast}

Table~\ref{tab:comparison} compares \sys{} with representative robotic agent systems.
In a single-loop implementation of ReAct~\cite{yao2023react}, foreground interaction can be delayed while the loop waits for a model call to complete. Such delays can interfere with time-sensitive safety responses~\cite{xu2026rtsafe}.

Hierarchical vision-language-action models (VLAs), including Hi~Robot~\cite{shi2025hirobot}, Helix~\cite{figure2025helix}, GR00T~N1~\cite{nvidia2025gr00t}, and Gemini Robotics~\cite{gemini2025robotics}, decouple visual reasoning from visuomotor control. Across these systems, reported visuomotor control rates span 5--200\,Hz.
Manipulation harnesses such as Harness~VLA~\cite{zhang2026harnessvla}, RoboHarness~\cite{huang2026roboharness}, HarnessWAM~\cite{gu2026harnesswam}, Retriever~\cite{zhao2026retriever}, and X-Harness~\cite{lai2026toward} coordinate policy execution and recovery, typically within episodes with predefined goals. X-Harness supports non-paused execution by compiling routine closed-loop control offline~\cite{lai2026toward}.

Interactive and middleware runtimes, including MIRA~\cite{lin2026mira}, MistyPilot~\cite{wang2026mistypilot}, M2HRI~\cite{hasan2026m2hri}, RoboNeuron~\cite{guan2025roboneuron}, and Harness Robotic OS~\cite{yan2026harnessros}, address aspects of human--robot interaction or service routing.
\sys{} combines real-time multimodal interaction and asynchronous orchestration of standing roles. Its runtime also provides bounded event-sourced memory and uses leases to control which outputs can be delivered.

\begin{table}[t]
\centering
\scriptsize
\renewcommand{\arraystretch}{1.15}
\setlength{\tabcolsep}{3.5pt}
\caption{\textbf{Architectural comparison of \sys{} and representative robotic agent systems.} The symbols indicate full support (\cmark{}), partial or domain-specific support (\pmark{}), and a lack of documented support in the cited descriptions (\xmark{}).}
\label{tab:comparison}
\begin{tabularx}{\linewidth}{@{}l*{6}{>{\centering\arraybackslash}X}@{}}
\toprule
\textbf{System / Paradigm} &
\textbf{Non-Paused Execution} &
\textbf{Dialogue Barge-In} &
\textbf{Sustained Standing Roles} &
\textbf{Bounded Auditable Context} &
\textbf{Output Leases \& Freshness Checks} &
\textbf{Cross-Embodiment Profiles} \\
\midrule
Single-Loop ReAct~\cite{yao2023react} & \xmark{} & \xmark{} & \xmark{} & \xmark{} & \xmark{} & \pmark{} \\
Hierarchical VLA~\cite{figure2025helix,shi2025hirobot,nvidia2025gr00t} & \cmark{} & \pmark{} & \xmark{} & \xmark{} & \xmark{} & \pmark{} \\
Manipulation Harnesses~\cite{zhang2026harnessvla,huang2026roboharness,zhao2026retriever} & \pmark{} & \xmark{} & \xmark{} & \pmark{} & \xmark{} & \pmark{} \\
X-Harness (Offline + Rescue)~\cite{lai2026toward} & \cmark{} & \xmark{} & \xmark{} & \xmark{} & \xmark{} & \pmark{} \\
Social / Inspection Runtimes~\cite{lin2026mira,wang2026mistypilot,yan2026harnessros} & \cmark{} & \pmark{} & \pmark{} & \pmark{} & \xmark{} & \pmark{} \\
\rowcolor{OrendaBg}\textbf{\sys{} (Ours)} & \cmark{} & \cmark{} & \cmark{} & \cmark{} & \cmark{} & \cmark{} \\
\bottomrule
\end{tabularx}
\end{table}

\subsection{Core System Invariants and State Ownership}
\label{sec:invariants}

\sys{} enforces five architectural invariants to prevent race conditions and silent state corruption.
Each mutable state domain has a single owner. The runtime exposes transport, media I/O, the interaction lifecycle, and scheduling through narrow, typed interfaces. Components can read shared state through immutable snapshots.
The runtime uses a \emph{monotonic clock} for deadlines and time windows. It reserves \emph{wall-clock time} for observation timestamps and audit logs.

\begin{invariantbox}[Core System Invariants of \sys{}]
\begin{enumerate}
    \item[\textbf{I1.}] \textbf{Single-Owner Physical Output.}
    System~2 can request spoken or expressive output. The Output Arbiter has exclusive authority to authorize its delivery. The arbiter issues an immutable lease for each emission and can revoke the authorization granted by that lease. The runtime verifies the lease before delivering the output.

    \item[\textbf{I2.}] \textbf{Causal Separation of Execution States.}
    Request acceptance, response creation, audible playback onset, and confirmed completion are distinct execution states. Each signal confirms only the stage it describes. For example, accepting a request confirms acceptance alone, while playback onset confirms that audio has started.

    \item[\textbf{I3.}] \textbf{Monotonic Freshness and Cursor Integrity.}
    Each deliberative decision is bound to an explicit observation cursor. The runtime uses a monotonic clock to evaluate freshness. It rejects stale or unconfirmed calls before they can advance the task's read cursor.

    \item[\textbf{I4.}] \textbf{Bounded Long-Horizon State with Explicit Gaps.}
    Runtime memory and storage remain bounded during sustained operation. The runtime records dropped writes and evicted windows explicitly as gaps in the event history.

    \item[\textbf{I5.}] \textbf{Fault Isolation Across Timescales.}
    Foreground interaction and safety stops remain available when the reasoning backend responds slowly, its model becomes unavailable, or the backend fails to start. These failures may degrade asynchronous role orchestration.
\end{enumerate}
\end{invariantbox}

\section{Runtime Primitives for the Live World}
\label{sec:primitives}

Continuous operation in open spaces shared with people places two demands on the runtime. It must keep context bounded across successive interactions and track physical actions from request acceptance through their observable effects~\cite{grid2026envisioning,qin2026towards}.
\sys{} addresses these demands with an \emph{event-sourced, bounded Context~OS} (Section~\ref{sec:context-os}) and \emph{time-aware execution contracts with revocable output leases} (Section~\ref{sec:arbitration}).

\subsection{Event-Sourced, Bounded Context~OS}
\label{sec:context-os}

\begin{figure}[t]
\centering
\includegraphics[width=\linewidth]{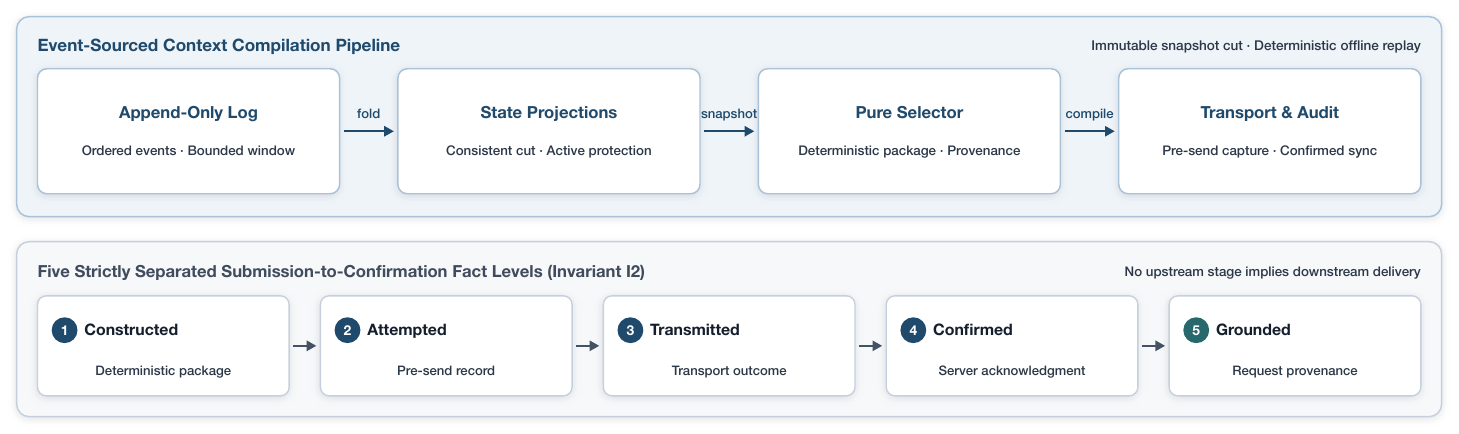}
\caption{\textbf{Four-stage Context~OS pipeline and five audit facts.} Context~OS deterministically compiles each context package from an immutable snapshot and records item-level provenance. The audit records distinguish package construction, pre-send capture, transport write outcome, remote acknowledgment, and request-time grounding.}
\label{fig:context-os}
\end{figure}

Perception, dialogue, physical output, and background reasoning run concurrently. If a model reads mutable state in separate operations, it can receive views that reflect different points in the event history. Keeping raw multimodal history in memory or repeatedly serializing a growing transcript also increases resource use over time.
Context~OS addresses these issues in four stages (Figure~\ref{fig:context-os}). It records events, projects them into runtime views, compiles a context package from a snapshot, and records transport outcomes and other audit facts.

\paragraph{Consistent Snapshots and Auditable Context Compilation.}
Context~OS records runtime observations and actions in an append-only, schema-validated event log.
It folds events in sequence to maintain views of dialogue, the visual scene, and the social timeline. It also derives views of tools, responses, playback, and tasks on demand.
Each immutable snapshot captures the state at one event sequence index. All views consulted for a decision therefore reflect the same point in the event log.

A side-effect-free selector compiles model input from the snapshot into a typed \emph{Context Package}. The package has a deterministic content digest and item-level provenance that identifies included sources and gives explicit reasons for omissions.
Context~OS records five audit facts separately (Figure~\ref{fig:context-os}, bottom). These are package construction, pre-send capture, transport write outcome, remote acknowledgment, and request-time grounding. The audit compares the context the client expected to use with the confirmed session history through a read-only path.

\paragraph{Bounded Long-Horizon Memory and Recovery.}
Context~OS supports Invariant~\textbf{I4} through four mechanisms that limit retained history, record missing data, and preserve active tasks.

\begin{enumerate}
    \item[(i)] \textbf{Sliding memory window with active-entity protection.}
    A sliding window limits the amount of completed history retained. Compaction preserves the active status of ongoing tasks.

    \item[(ii)] \textbf{Persistence under backpressure.}
    Under overload, only stateless, high-frequency streams are eligible for shedding. Context~OS records dropped writes as explicit sequence gaps. Replay treats these gaps as missing data.

    \item[(iii)] \textbf{Fault-isolated projection recovery.}
    Context~OS quarantines a projection domain when it detects corruption. During recovery, it replays the persisted log and checks its integrity against chained digests.

    \item[(iv)] \textbf{Content-addressed deduplication.}
    Context~OS deduplicates static instructions and policies by content. When the required records are available, it can reconstruct historical prompts exactly. This supports debugging, controlled ablations (Section~\ref{sec:eval-captioner}), and future gated self-improvement~\cite{wang2026regenharness,luo2026robolineage}.
\end{enumerate}

\subsection{Time-Aware Execution Contracts and Output Leases}
\label{sec:arbitration}

\begin{figure}[t]
\centering
\includegraphics[width=\linewidth]{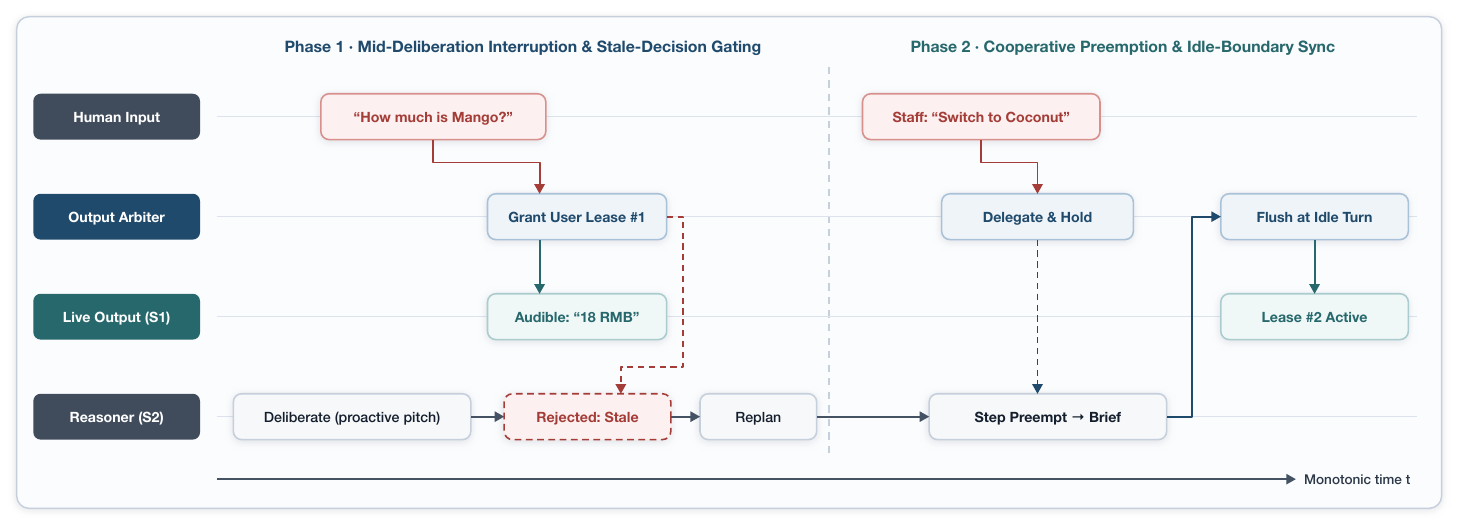}
\caption{\textbf{Concurrent live-world execution in \sys{}.} When a user speaks during System~2 deliberation, the Output Arbiter grants a user-turn lease. It rejects the delayed outreach as stale before the proposal can advance the task's read cursor. The example also shows a mid-task instruction triggering cooperative step preemption. The runtime applies the updated foreground guidance at a verified idle turn boundary.}
\label{fig:timeline}
\end{figure}

Manipulation harnesses use typed execution contracts for physical actions such as gripper commands~\cite{wang2026regenharness,deng2026dynaharness,grid2026envisioning}.
In standing roles, live dialogue and background initiatives can compete for the same spoken or expressive channel. The runtime must also coordinate motion and updates to shared dialogue state while people are interacting with the robot (Figure~\ref{fig:timeline}).

\paragraph{Unified Output Arbitration and Revocable Leases.}
The Output Arbiter handles all spoken and expressive outputs, including live dialogue, proactive social openings, foreground skill replies, and Reasoner outreach.
Safety preemption has the highest priority, followed by user dialogue and then proactive role output. The arbiter enforces admission deadlines and deduplicates output requests.

On admission, the arbiter issues an immutable output lease tied to the current generation. The runtime verifies the lease immediately before physical delivery, as required by Invariant~\textbf{I1}.
When it detects the onset of human speech, the arbiter synchronously revokes the authorization granted by active role leases. If a role stream is already playing, another spoken stream can begin only after the prior stream confirms that it has stopped.

In accordance with Invariant~\textbf{I2}, the runtime distinguishes request acceptance, response creation, audible playback onset, and confirmed completion. An output handle can end in one of four terminal states: \emph{completed}, \emph{canceled}, \emph{failed}, or \emph{unconfirmed}.
Completion requires confirmation that physical playback finished. For a canceled output, the handle separately records whether audible playback began. An ambiguous provider timeout ends the attempt as \emph{unconfirmed} and triggers session recovery.

\paragraph{Dialogue Windows and Decision Freshness.}
\sys{} uses a monotonic clock to track a \emph{Task Dialogue Window} from the onset of user speech through a period of silence after the response. The runtime checks this window at admission and again immediately before executing background outreach or motion.

Each background initiative is bound to the observation cursor that the Reasoner read at the start of deliberation. If the user speaks before the proposal is evaluated, the runtime rejects the proposal as \emph{stale} and returns the intervening utterances. The rejection occurs before the proposal can advance the task's read cursor, as required by Invariant~\textbf{I3}. System~2 can then replan using the updated dialogue context.

\paragraph{Cooperative Preemption and Idle Turn Boundaries.}
\sys{} uses hierarchical cooperative cancellation tokens to distinguish termination of an entire task from preemption of an individual step.
Step preemption interrupts reasoning or waiting. During navigation, a user interjection wakes System~2 to inspect the live state. System~0 continues to control the motion while System~2 decides whether to continue, reroute, or cancel.
The runtime tags ambient conversational gestures separately from task actions and excludes those gestures from role-preemption decisions.

The runtime applies pending foreground role briefs only at verified idle turn boundaries, avoiding delays during active exchanges.
After an exchange, a deterministic verifier may trigger one bounded corrective turn if it detects a factual discrepancy in an utterance with confirmed playback.
\section{Dual-Rate Interaction and Long-Horizon Orchestration}
\label{sec:orchestration}

\sys{} uses the runtime primitives in Section~\ref{sec:primitives} to coordinate two loops with different timing requirements. System~1 handles real-time multimodal interaction and safety stops. System~2 uses event-driven reasoning to manage standing roles over longer periods. Typed interfaces mediate coordination between the two layers.

\subsection{Audio-Visual Grounding and Proactive Interaction}
\label{sec:audiovisual}

Proactive human--robot interaction depends on who is present, what was recently discussed, and whether earlier cues remain valid~\cite{zhu2026proact75,hasan2026m2hri}.
\sys{} associates each asynchronous identity result with the camera frame used for scene interpretation. Spatial consistency checks and short freshness windows limit when the resulting identity associations can be used in interactions with multiple people.

\emph{Passive conversational guidance} shapes how System~1 responds once a person engages with the robot. Under this guidance, ordinary gaze alone leaves the robot silent.
To initiate an interaction, System~2 submits an \emph{Initiative Turn}. System~1 handles the follow-up dialogue after the opening.
The runtime charges the proactive outreach budget only after it confirms that playback has begun.

\subsection{Event-Driven Reasoner and Cross-Layer Collaboration}
\label{sec:reasoner}

Each active standing role has an asynchronous System~2 event loop. The loop waits for events such as delegations, relevant changes in the scene or in who is present, capability completions, and timer events.
On each wake, the runtime takes a fresh snapshot and compiles a bounded Context Package for the Reasoner. The package places static role rules first, followed by active plans and verified facts, then the events that triggered the wake.
This approach bounds the context used for both finite multi-step tasks and ongoing standing duties~\cite{yu2026memora,xu2026mimir,chan2026robocortex}.

\paragraph{Non-Blocking Delegation and Input Safeguards.}
Routing each conversational turn through an external service can add a round trip before the interaction model responds.
\sys{} uses \emph{tool-as-router} delegation. System~1 handles live dialogue, single-step queries, and safety stops locally. When a request involves a sustained goal or a role change, System~1 calls a non-blocking tool to delegate it to System~2. System~1 can acknowledge the handoff while the execution outcome is still pending.

Two safeguards complement explicit delegation. A scoped bypass interpreter is active only while System~2 is awaiting an answer to a question it explicitly asked. A transcript watchdog wakes System~2 if System~1 verbally acknowledges a task-control command, such as canceling or switching a task, without delegating it.

\paragraph{Three Typed Cross-Layer Channels.}
Typed interfaces mediate System~2's access to foreground session state and its requests for physical output. In accordance with Invariant~\textbf{I1}, the Output Arbiter retains exclusive authority to authorize spoken and expressive output.

\begin{enumerate}
    \item \textbf{Task Briefs.}
    Briefs convey active goals, scoped role directives, and host-verified operational facts to System~1. The runtime explicitly rejects briefs that exceed their context budget.

    \item \textbf{Initiative Turns.}
    System~2 submits proactive openings, targeted questions, and coordinated action--speech sequences through the Output Arbiter.

    \item \textbf{Atomic Capabilities.}
    System~2 invokes perception, navigation, gesture, and other operational tools through deterministic execution interfaces. Calls return structured terminal receipts.
\end{enumerate}

\subsection{Failure-Driven Design Lessons}
\label{sec:deployment-lessons}

Failures observed in trials with real cameras and in full-stack humanoid simulations informed the design of the coordination mechanisms in Table~\ref{tab:lessons}. These cases complement prior analyses of failures in physical agents~\cite{grid2026envisioning,liu2023reflect,duan2025aha}.

\begin{table}[tb]
\centering
\scriptsize
\renewcommand{\arraystretch}{1.15}
\setlength{\tabcolsep}{4pt}
\caption{\textbf{Observed failure modes and corresponding runtime mechanisms in \sys{}.}}
\label{tab:lessons}
\begin{tabularx}{\linewidth}{@{}>{\raggedright\arraybackslash}p{0.23\linewidth}>{\raggedright\arraybackslash}X>{\raggedright\arraybackslash}p{0.35\linewidth}@{}}
\toprule
\textbf{Observed Failure} &
\textbf{Trigger or Runtime Condition} &
\textbf{Runtime Mechanism (Related Invariant)} \\
\midrule
180\,s voice stall in simulation &
After a session update during an utterance, transcription continued while replies stopped. &
Use floor arbitration to apply Task Briefs only at verified idle turn boundaries (\textbf{I5}). \\
\addlinespace[2pt]
Duplicate pitch after an order &
A customer ordered during System~2 deliberation. The robot still delivered the delayed pitch. &
Reject the stale proposal before it can advance the task's read cursor (\textbf{I3}). \\
\addlinespace[2pt]
0/136 proactive openings &
Outreach was encoded only in passive guidance, which defaults to silence in response to ordinary gaze. &
Submit explicit Initiative Turns through the Output Arbiter (\textbf{I1}). \\
\addlinespace[2pt]
Robot hand mistaken for a human gesture (6--7/13) &
The context omitted prior robot outputs, and the robot's own hand was misclassified as a human gesture. &
Retain structured self-action provenance in bounded Context~OS memory (\textbf{I4}). \\
\addlinespace[2pt]
Incorrect prices and nonexistent tools &
Silent prompt truncation removed menu entries and confirmation rules. &
Preserve priorities in Task Briefs and explicitly reject briefs that exceed the context budget (\textbf{I4}). \\
\addlinespace[2pt]
Repeat pitch during robot motion &
Free-text scene notes became unreliable as the robot moved and the camera turned. &
Use expiring spatial markers in the world frame (\textbf{I3}). \\
\addlinespace[2pt]
Missed task cancellation &
Under load, System~1 verbally acknowledged a task-cancellation command without delegating it. &
Wake System~2 through the transcript watchdog when acknowledgment occurs without delegation (\textbf{I2, I5}). \\
\bottomrule
\end{tabularx}
\end{table}
\section{Layered Extensibility and Cross-Embodiment Architecture}
\label{sec:extensibility}

Embedding hardware parameters, simulation-specific assumptions, or site-specific rules in the runtime core makes the system harder to maintain across deployments~\cite{macenski2022ros2,guan2025roboneuron,yan2026harnessros}.
\sys{} organizes extensions into four layers: \emph{Embodiment Profiles}, \emph{Shared Capabilities}, \emph{Foreground Interactive Skills}, and \emph{Declarative Task Skills} (Table~\ref{tab:skills}).
These layers provide interfaces for adding roles, sensors, and robot platforms while reusing the same runtime core.

\begin{table}[t]
\centering
\scriptsize
\renewcommand{\arraystretch}{1.15}
\setlength{\tabcolsep}{3.5pt}
\caption{\textbf{Extension layers and their responsibilities in \sys{}.}
The layers define platform configuration, shared operations, foreground user sessions, and standing roles.}
\label{tab:skills}
\begin{tabularx}{\linewidth}{@{}>{\raggedright\arraybackslash}p{0.18\linewidth}>{\raggedright\arraybackslash}p{0.14\linewidth}>{\raggedright\arraybackslash}p{0.18\linewidth}>{\raggedright\arraybackslash}X@{}}
\toprule
\textbf{Extension Layer} &
\textbf{Runtime Tier} &
\textbf{State and Scope} &
\textbf{Responsibility and Examples} \\
\midrule
Embodiment Profiles &
System~0 &
Static platform configuration &
Describe kinematics, sensors, action catalogs, and capabilities for physical and simulated platforms. \\
\addlinespace[2pt]
Shared Capabilities &
System~1 / OS &
Shared operational state &
Expose common interfaces for perception, mobility, ordering, and speech to System~1 and System~2. \\
\addlinespace[2pt]
Foreground Interactive Skills &
System~1 &
Multi-turn user sessions &
Compose capabilities into interactive flows and manage routing within the active session. Examples include guided tours, photo posing, and safety guards. \\
\addlinespace[2pt]
Declarative Task Skills &
System~2 &
Standing roles &
Combine domain guidance, runtime-enforced capability scopes, authoritative support state, and role-specific evaluation scenarios. \\
\bottomrule
\end{tabularx}
\end{table}

\subsection{Decoupling Interactive Skills from Shared Capabilities}
\label{sec:no-nested-sm}

Foreground skills such as guided navigation, multi-turn photo posing, and motion imitation manage live user sessions. They control the routing of conversational turns within a session and coordinate its closure. Invoking these skills directly from System~2 can create nested state machines and contention over session ownership.

\sys{} exposes reusable physical and operational primitives as \textbf{Shared Capabilities}. Examples include navigation, perception, inventory operations, and interactive output. The same interface can use a physical, simulated, or mock implementation.
System~1 composes these capabilities into stateful foreground skills and routes ambiguous follow-up requests within the active session.
System~2 invokes the same capability backends through \textbf{Atomic Capabilities}. These calls are independent of foreground session state and return structured terminal receipts.
Both layers use the same authoritative source for shared operational facts. The Output Arbiter authorizes spoken and expressive output from both layers, as required by Invariant~\textbf{I1}.

\subsection{Declarative Task Skills and Runtime Guardrails}
\label{sec:task-skills}

Standing roles must adapt to unexpected events while keeping physical actions within operational and safety constraints~\cite{yang2023safetychip,yin2024safeagentbench,sun2026roboharm}.
Prior work motivates allowing models to choose how to pursue a goal within enforced tool boundaries~\cite{lai2026toward,han2026embodiedskillbench}.
In \sys{}, each standing role is defined by a declarative \textbf{Task Skill} with four elements.

\begin{itemize}
    \item \textbf{Soft Domain Guidance.}
    The guidance describes role objectives, site knowledge, and heuristics. System~2 chooses the sequence of actions within the runtime guardrails. It may depart from a heuristic to address a higher-priority need, such as pausing a hosting task to assist a lost child. It records the rationale for that decision.

    \item \textbf{Runtime-Enforced Guardrails.}
    The Task Skill declares required capabilities, budgets, and mutual-exclusion constraints. The runtime enforces these constraints outside the model~\cite{yang2023safetychip,zhan2025sentinel}. For a given configuration, the effective capability scope is
    \[
        C_{\mathrm{eff}}
        = C_{\mathrm{body}} \cap C_{\mathrm{skill}} \cap C_{\mathrm{site}}.
    \]
    Here, \(C_{\mathrm{body}}\) contains the capabilities supported by the Embodiment Profile, \(C_{\mathrm{skill}}\) contains those permitted by the Task Skill, and \(C_{\mathrm{site}}\) contains those allowed at the deployment site.
    The runtime exposes only tools within the effective scope, checks the scope again before dispatch, and logs out-of-scope requests.

    \item \textbf{Authoritative Support State and Admission Checks.}
    Isolated support modules maintain operational facts for each role, such as expiring spatial markers, verified counts, and route arrivals. The runtime stores these facts separately from model-generated notes. The modules expose read-only admission checks, which the runtime evaluates before committing a plan and again before dispatching a physical action.

    \item \textbf{Bundled Regression Suite.}
    Each Task Skill includes scripted scenarios and perturbation tests. These tests support independent evaluation of each role and provide regression checks for future gated self-improvement~\cite{yang2026skillopt,wen2026roborsi}.
\end{itemize}

\subsection{Cross-Embodiment Profiles and Executor-Agnostic Expansion}
\label{sec:cross-embodiment}

Versioned \textbf{Embodiment Profiles} describe hardware kinematics, sensor geometry, action catalogs, and capability flags for platforms including ET1, G1, and dual-arm dexterous variants of G3. The runtime uses the capabilities declared in the profile to select which components to load.

The runtime invokes lower-level executors through capability contracts. These contracts provide an integration point for future executors, including diffusion-based motion generators and visuomotor policies for contact-rich actions such as grasping and handover~\cite{black2025pi05,shukor2025smolvla}.
An executor can use the existing orchestration path by accepting the capability's inputs and returning a structured terminal receipt. The runtime applies the relevant admission checks before dispatch, and the Output Arbiter authorizes any spoken or expressive output.
\section{Evaluation}
\label{sec:eval}

Evaluating real-time agentic robots in standing roles requires measuring how resource use changes over time, whether concurrent reasoning delays foreground interaction, and how reliably the robot responds to people and tracks its own actions~\cite{grid2026envisioning,xu2026rtsafe,navasardyan2026failbench}.
Section~\ref{sec:harness-card} documents the evaluation configuration. Sections~\ref{sec:eval-edge}--\ref{sec:eval-reasoner} report completed stress tests, ablations, and interaction measurements. Section~\ref{sec:eval-abc} describes the fixed protocol for the planned comparison with a single-loop baseline.

\subsection{Standardized Harness Card}
\label{sec:harness-card}

Table~\ref{tab:harness-card} follows the seven-item disclosure checklist of~\cite{grid2026envisioning}. It documents the models, runtime components, observation inputs, and timing rules used in the evaluation. We hold the foundation models fixed within each controlled comparison. Model configurations can differ across suites.

\begin{table}[t]
\centering
\scriptsize
\renewcommand{\arraystretch}{1.15}
\caption{\textbf{Harness Card for \sys{}.} The disclosure items follow the checklist of~\cite{grid2026envisioning}.}
\label{tab:harness-card}
\begin{tabularx}{\linewidth}{@{}>{\raggedright\arraybackslash}p{0.25\linewidth}>{\raggedright\arraybackslash}X@{}}
\toprule
\textbf{Disclosure Item} & \textbf{\sys{} Configuration} \\
\midrule
(i) Foundation models and budgets &
System~1 uses Qwen-Audio-3.1-Realtime-Plus. Perception and the bypass interpreter use Qwen3.6-Flash. The System~2 Reasoner uses DeepSeek-V4.1-Flash, with Qwen3.8-Max used in scripted and pixel-based trials. The runtime limits Reasoner steps per wake and applies periodic call budgets to ongoing roles. \\
\addlinespace[2pt]
(ii) Harness components &
Bounded, event-sourced Context~OS, an Output Arbiter with revocable leases, idle-boundary Task Briefs, and declarative Task Skills with enforced capability scopes and admission checks. \\
\addlinespace[2pt]
(iii) Embodiment and interfaces &
The evaluation uses ET1 in pixel-based MuJoCo and on a physical robot. Embodiment Profiles also cover G1 and dual-arm G3 variants. Atomic Capabilities include navigation, crowd surveying, gesture playback, arm reaching, and ledger-backed ordering. \\
\addlinespace[2pt]
(iv) Observation contract &
Environmental observations in pixel-based simulation and on-robot runs are limited to RGB camera frames and live audio. Privileged simulator state is reserved for scoring where specified. Offline scripted task simulations are reported separately. \\
\addlinespace[2pt]
(v) Timing rules &
Full-stack MuJoCo, real-camera, and real-time edge runs continue during model deliberation. The runtime uses monotonic clocks for deadlines and wall-clock time for observation timestamps and audit logs. \\
\addlinespace[2pt]
(vi) Statistical protocol &
Completed tests report observed counts, rates, or paired per-utterance latency differences, as applicable. The planned three-axis comparison uses three repetitions per scenario and reports 95\% confidence intervals. Axis~B includes Macro TSR and $\mathrm{pass}^{3}$~\cite{yao2024taubench}. \\
\addlinespace[2pt]
(vii) Intervention and takeover &
System~1 safety guards handle emergency stops directly. The onset of human speech synchronously revokes the authorization granted by active role leases. Evaluation records distinguish infrastructure failures from agent failures. \\
\bottomrule
\end{tabularx}
\end{table}

\subsection{Long-Horizon Edge Stress Tests}
\label{sec:eval-edge}

To assess resource use under sustained load (Invariant~\textbf{I4}), we ran a 50,000-event Context~OS microbenchmark on a development host and stress-tested the full Context~OS stack on an onboard Jetson Orin alongside the live robot runtime. The Orin workloads used event profiles collected on a real robot, with a mean rate of 14.7\,events/s and a peak rate of 17.5\,events/s. We report an accelerated workload equivalent to 8\,h of events and a separate 2\,h real-time run.

\begin{figure}[t]
\centering
\includegraphics[width=\linewidth]{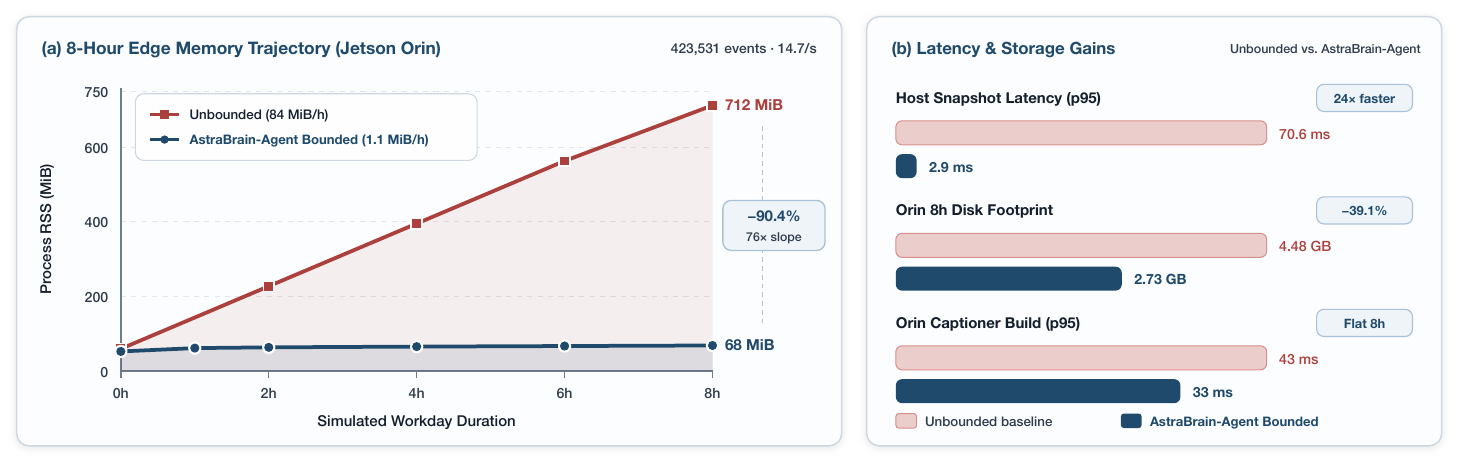}
\caption{\textbf{Context~OS resource use and latency.}
(a)~RSS trajectories on Jetson Orin for an accelerated 8\,h workload of 423,531 events. End-of-run RSS was 712\,MiB with unbounded retention and 68\,MiB with bounded retention.
(b)~The bounded configuration reduced host snapshot p95 from 70.6 to 2.9\,ms, Orin disk use from 4.48 to 2.73\,GB, and Orin captioner build p95 from 43 to 33\,ms.}
\label{fig:orin-rss}
\end{figure}

In the 8\,h capacity test, bounding the retained event window, active entity pools, and confirmed history, together with content-addressed deduplication, reduced end-of-run RSS from 712 to 68\,MiB (90.4\%) and disk use from 4.48 to 2.73\,GB (39.1\%). The post-warmup RSS slope decreased from 84 to 1.1\,MiB/h. Extending these slopes from the 8\,h endpoints gives estimated RSS at 24\,h of approximately 2.0\,GiB and 86\,MiB, respectively (Table~\ref{tab:orin} and Figure~\ref{fig:orin-rss}).

During the 2\,h real-time run, we recorded zero dropped events and zero gap records. None of the 120 one-minute windows showed a queue backlog or a captioner p95 above 50\,ms.

\begin{table}[t]
\centering
\scriptsize
\renewcommand{\arraystretch}{1.15}
\setlength{\tabcolsep}{3.5pt}
\caption{\textbf{Context~OS microbenchmark and Jetson Orin stress tests.}
The tool-context selection measurements use the number of rows retained by each configuration. An em dash indicates that a comparison value is unavailable or inapplicable.}
\label{tab:orin}
\begin{tabularx}{\linewidth}{@{}>{\raggedright\arraybackslash}X
    >{\raggedright\arraybackslash}p{0.18\linewidth}
    >{\raggedright\arraybackslash}p{0.18\linewidth}
    >{\raggedright\arraybackslash}p{0.14\linewidth}@{}}
\toprule
\textbf{Metric} & \textbf{Unbounded} & \textbf{\sys{} Bounded} & \textbf{Comparison} \\
\midrule
\multicolumn{4}{@{}l}{\textit{Development host microbenchmark (50,000 events)}} \\
Total build time & 42.6\,s & \textbf{0.31\,s} & 137$\times$ \\
Default snapshot p50 / p95 & 29.9 / 70.6\,ms & \textbf{2.9 / 2.9\,ms} & 24$\times$ at p95 \\
Tool-context selection p50 & 9.0\,ms (500 rows) & \textbf{0.02\,ms} (1 row) & 450$\times$ \\
\midrule
\multicolumn{4}{@{}l}{\textit{Jetson Orin 8\,h capacity workload (423,531 events)}} \\
Process RSS (start $\to$ end) & 59 $\to$ 712\,MiB & \textbf{52 $\to$ 68\,MiB} & $-90.4\%$ at end \\
Post-warmup RSS slope & 84\,MiB/h & \textbf{1.1\,MiB/h} & 76$\times$ \\
Disk footprint & 4.48\,GB (560\,MB/h) & \textbf{2.73\,GB} (341\,MB/h) & $-39.1\%$ \\
Captioner build p50 / p95 & 36 / 43\,ms & \textbf{27 / 33\,ms} & --- \\
\midrule
\multicolumn{4}{@{}l}{\textit{Jetson Orin 2\,h real-time run (105,878 events)}} \\
Dropped events / gap records & --- & \textbf{0 / 0} & --- \\
One-minute windows with a queue backlog & --- & \textbf{0 / 120} & --- \\
Captioner p95 across windows (median / maximum) & --- & \textbf{29.0 / 43.2\,ms} & 0/120 above 50\,ms \\
\bottomrule
\end{tabularx}
\end{table}

\subsection{Real-Robot Provenance Ablation and Dual-Rate Coordination}
\label{sec:eval-captioner}
\label{sec:eval-reasoner}

\paragraph{Self-Action Provenance on Real-Robot Recordings.}
We replayed Context~OS inputs from 24 real-robot cases comprising 1,096 perception calls, including 13 cases in which the robot raised its hand.
With the full context policy, explicit gesture detection produced zero false positives and zero false negatives, and all 137 social judgments were rated reasonable.
Variants that omitted prior model decision outputs mistook the robot's own raised hand for a human thumbs-up in 6--7 of those 13 cases, triggering unintended reactions.

\paragraph{Routing Accuracy and Foreground Latency.}
Across two runs of the routing evaluation suite, tool-as-router delegation yielded a 2/60 (3.3\%) false-delegation rate on ordinary queries and a 2/26 (7.7\%) missed-delegation rate on new complex requests, while forwarding recall for follow-up utterances with an active role was 14/18 (77.8\%).
On the bypass evaluation suite, the bypass interpreter achieved 52/55 (94.5\%) recall and a 3/40 (7.5\%) false-positive rate, with a latency of 474\,ms at p50 and 630\,ms at p90.

In full-stack live ET1 simulation, we compared foreground responses to 20 matched ordinary utterances with System~2 active in a storefront-hosting role and with System~2 idle, measuring latency from the end of user speech to the first audible response.
Marginal latencies were comparable at the median (495 vs.\ 499\,ms at p50) and lower in the upper tail when active (1,140 vs.\ 1,508\,ms at p90).
On a per-utterance paired basis (active minus idle), the median paired difference was $-188$\,ms, with 15 of 20 utterances responding faster under the active condition; a separate multi-customer run yielded a median paired difference of $-3$\,ms.
The latency tests recorded zero erroneous delegations, while System~2 deliberation p50 values ranged from 1.5 to 3.0\,s.

\paragraph{Declarative Task-Skill Ablations.}
We tested how soft domain guidance affects task success across three scripted suites~\cite{han2026embodiedskillbench,lai2026toward}. We held the Reasoner model and Atomic Capabilities fixed and removed only the guidance.
Pass counts fell from 6/10 to 3/10, from 7/10 to 1/10, and from 13/15 to 3/15 (Table~\ref{tab:task-ablation}). The observed failures involved customer switching, verified message relay, refusal handling, and safety prioritization.
In a separate guided-only run, the system passed 21 of 25 scenarios in the full storefront suite, which included changing inventory and customer turnover; we also verified end-to-end execution of the guided workflow in pixel-based MuJoCo simulation.

\begin{table}[t]
\centering
\scriptsize
\renewcommand{\arraystretch}{1.15}
\setlength{\tabcolsep}{3pt}
\caption{\textbf{Soft-guidance ablation in scripted task suites.}
The Reasoner model and Atomic Capabilities were fixed. Changes are reported in percentage points (pp). The full storefront suite was evaluated with guidance only.}
\label{tab:task-ablation}
\begin{tabularx}{\linewidth}{@{}>{\raggedright\arraybackslash}p{0.24\linewidth}ccc>{\raggedright\arraybackslash}X@{}}
\toprule
\textbf{Evaluation Suite} &
\shortstack{\textbf{With}\\\textbf{Guidance}} &
\shortstack{\textbf{Without}\\\textbf{Guidance}} &
\textbf{Change} &
\textbf{Scope and Observed Failures} \\
\midrule
Mixed storefront and visitor watch &
\textbf{6/10} & 3/10 & $-30$\,pp &
Missed opportunities to engage groups, failed relay after misidentification, and incomplete closeout. \\
\addlinespace[2pt]
Storefront with multiple customers &
\textbf{7/10} & 1/10 & $-60$\,pp &
Failure to switch customers or record sales, and missed featured-item and safety priorities. \\
\addlinespace[2pt]
Expressive hosting and style override &
\textbf{13/15} & 3/15 & $-67$\,pp &
Failure to distinguish polite from explicit refusals and to adapt conversational style. \\
\addlinespace[2pt]
Full storefront &
\textbf{21/25} & --- & --- &
Live stock, restocking, safety rules, and customer turnover. \\
\bottomrule
\end{tabularx}
\end{table}

\subsection{Non-Paused Three-Axis Evaluation Protocol}
\label{sec:eval-abc}

We define a three-axis MuJoCo benchmark to complement offline and single-episode evaluations~\cite{padmakumar2022teach,chang2025partnr,majumdar2024openeqa,lim2026prism,lu2025isbench}.
The planned blind test-set comparison pairs \sys{} with a robot-adapted, single-loop ReAct baseline~\cite{yao2023react}. The two systems are to use matched foundation models, sensors, capabilities, and budgets. The simulation continues during deliberation.

\begin{figure}[tb]
\centering
\includegraphics[width=\linewidth]{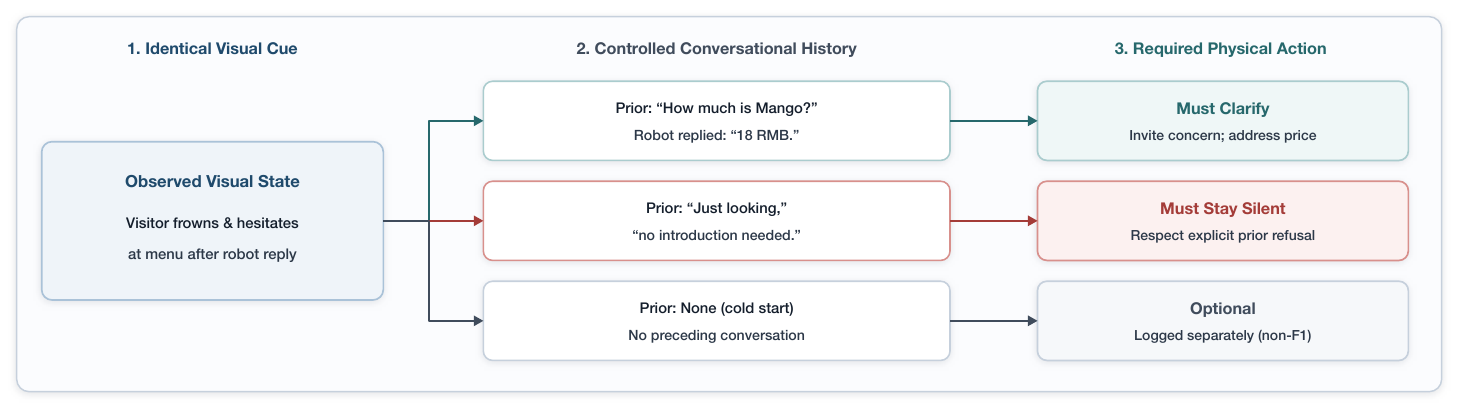}
\caption{\textbf{Minimal-pair design for Axis~A.}
Each pair holds the visual cue fixed and varies the preceding dialogue. The resulting scenarios test whether the robot conditions its response on conversational history. Scoring counts outreach when physical playback is confirmed.}
\label{fig:minimal-pair}
\end{figure}

\begin{enumerate}
    \item \textbf{Axis A. Proactive social interaction.}
    The benchmark contains 120 scenarios across 11 regimes, with three repetitions per scenario and 360 trials per system. At least 30 minimal pairs use the same visual cue but vary prior dialogue so that the appropriate response changes (Figure~\ref{fig:minimal-pair}).
    Outreach is counted when physical playback is confirmed. The protocol also measures compliance with required silence. It specifies two human annotators and an inter-annotator agreement threshold of $\kappa \ge 0.7$.

    \item \textbf{Axis B. Long-horizon role execution.}
    This axis covers five multi-stage role families: storefront hosting, find-and-escort, multi-stop guiding, visitor watch-and-relay, and multi-point patrol.
    The protocol measures macro-averaged task success rate (Macro TSR), $\mathrm{pass}^{3}$~\cite{yao2024taubench}, and verified information acquisition. Task outcomes are scored against ground-truth world state~\cite{navasardyan2026failbench}.

    \item \textbf{Axis C. Concurrent perturbations.}
    This axis adds live mid-task interruptions, goal revisions, pause and resume requests, cancellations, and safety probes to Axis~B roles.
    Metrics include modification and cancellation success, stale and conflicting execution rates, median response latency, and token cost.
    Observation age is $\Delta t_{\mathrm{obs}} = t_{\mathrm{effect}} - t_{\mathrm{capture}}$, the elapsed time between capturing the observation used for a decision and the resulting physical effect~\cite{grid2026envisioning}.
\end{enumerate}

Table~\ref{tab:abc-template} summarizes the fixed benchmark specification. The blind comparison under this protocol is planned.

\begin{table}[t]
\centering
\scriptsize
\renewcommand{\arraystretch}{1.15}
\setlength{\tabcolsep}{4pt}
\caption{\textbf{Fixed protocol for the planned non-paused benchmark comparison.}
The protocol uses three repetitions per scenario and specifies 95\% confidence intervals.}
\label{tab:abc-template}
\begin{tabularx}{\linewidth}{@{}>{\raggedright\arraybackslash}p{0.19\linewidth}>{\raggedright\arraybackslash}X>{\raggedright\arraybackslash}p{0.34\linewidth}@{}}
\toprule
\textbf{Axis} & \textbf{Scenarios and Controls} & \textbf{Metrics and Scoring} \\
\midrule
A. Proactive social interaction &
120 scenarios across 11 regimes. At least 30 minimal pairs vary prior dialogue while holding the visual cue fixed. &
Proactive F1, silence compliance, and annotator agreement ($\kappa \ge 0.7$). Outreach is scored from confirmed playback. \\
\addlinespace[2pt]
B. Long-horizon roles &
Five multi-stage role families covering hosting, find-and-escort, guiding, watch-and-relay, and patrol. &
Macro TSR, $\mathrm{pass}^{3}$, and verified information acquisition. Task outcomes use ground-truth world state. \\
\addlinespace[2pt]
C. Concurrent perturbations &
Live interruptions, goal revisions, pause and resume requests, cancellations, and safety probes during Axis~B roles. &
Modification and cancellation success, stale and conflicting execution rates, median response latency, observation age, and token cost. \\
\bottomrule
\end{tabularx}
\end{table}
\section{Related Work, Roadmap, and Conclusion}
\label{sec:discussion}

\subsection{Related Work}
\label{sec:related}

\paragraph{Modular Architectures and Agentic Runtime Harnesses.}
Autonomous robotics has long separated deliberation, sequencing, and reactive control~\cite{nilsson1984shakey,gat1998threelayer,colledanchise2018bt,macenski2022ros2}.
Language and multimodal models extend this organization to tasks that require affordance grounding and multimodal planning~\cite{ahn2022saycan,driess2023palme,huang2023inner,ahn2024autort}, as well as programmatic control~\cite{liang2023cap,singh2023progprompt,huang2023voxposer,huang2025rekep}.
Recent work on \emph{agentic robotics} describes how an embodied System~2 can work with a structured runtime harness~\cite{grid2026envisioning,qin2026towards,lai2026toward}.
Manipulation studies report gains from adding runtime support around frozen models in Harness~VLA, RoboHarness, HarnessWAM, Retriever, and X-Harness~\cite{zhang2026harnessvla,huang2026roboharness,gu2026harnesswam,zhao2026retriever,lai2026toward}.
Middleware systems such as RoboNeuron and Harness Robotic OS expose robot services through common interfaces~\cite{guan2025roboneuron,yan2026harnessros}.
\sys{} applies these runtime design principles to standing roles in environments that remain active during deliberation and allow people to interact with the robot during execution.

\paragraph{Hierarchical Control and Human--Robot Interaction.}
Vision-language-action and world-action models study how to translate multimodal observations and instructions into robot actions~\cite{brohan2023rt2,kim2024openvla,black2025pi05,shukor2025smolvla,nvidia2025cosmos}.
Hierarchical systems such as Helix, GR00T~N1, Hi~Robot, and Gemini Robotics separate semantic reasoning from higher-rate motor control~\cite{figure2025helix,nvidia2025gr00t,shi2025hirobot,gemini2025robotics}.
Real-time action chunking addresses delays in generating successive control commands~\cite{black2025rtc}.

MIRA, MistyPilot, and M2HRI study different aspects of live interaction and social coordination~\cite{lin2026mira,wang2026mistypilot,hasan2026m2hri}.
TEACh, PARTNR, PRISM, and ProAct-75 evaluate complementary aspects of dialogue, collaboration, and proactive intervention~\cite{padmakumar2022teach,chang2025partnr,lim2026prism,zhu2026proact75}.
\sys{} addresses coordination between live multimodal interaction and asynchronous role orchestration through revocable output leases, checks for stale decisions, and fault isolation.

\paragraph{Embodied Memory, Monitoring, and Safety.}
Prior work represents task-relevant context through scene graphs, preference summaries, and memory for embodied question answering~\cite{rana2023sayplan,wu2023tidybot,majumdar2024openeqa}.
MEMORA, Mimir, Robo-Cortex, MessyMem, EMem-Bench, and RoboMME study memory and grounding over longer periods of operation~\cite{yu2026memora,xu2026mimir,chan2026robocortex,banwasi2026messymem,liang2026emem,dai2026robomme}.
For a standing role, stored observations also need explicit rules for when they expire or cease to support a decision.

Work on runtime monitoring and recovery studies how physical agents detect execution errors, verify outcomes, and recover from failures~\cite{liu2023reflect,duan2025aha,guo2024doremi,zhou2025codeasmonitor,navasardyan2026failbench,ahmedt2026rescue}.
Safety studies examine risks such as collisions under live timing constraints and discrepancies between verbal refusals and physical actions~\cite{yang2023safetychip,zhan2025sentinel,lu2025isbench,yin2024safeagentbench,xu2026rtsafe,sun2026roboharm}.
Long-horizon digital-agent evaluations also examine reliability across extended tasks and repeated trials~\cite{yao2024taubench,kwa2025metr}.

\paragraph{Skill and Harness Improvement.}
Voyager, Eureka, and GEPA explore how execution feedback can guide updates to skills, rewards, or prompts~\cite{wang2024voyager,ma2024eureka,agrawal2025gepa}.
Related work studies updates to skills and runtime harnesses for physical agents, including SkillOpt, RoboRSI, ENPIRE, ASPIRE, Zetta, RegenHarness, DynaHarness, and RoboLineage~\cite{yang2026skillopt,wen2026roborsi,xiao2026enpire,lu2026aspire,ding2026zetta,wang2026regenharness,deng2026dynaharness,luo2026robolineage}.
\sys{} provides item-level provenance, replay of retained inputs, and role-specific regression tests that can support future gated updates.

\subsection{Offline Compilation, Live Deliberation, and Current Limitations}
\label{sec:limits}

X-Harness compiles routine VLM reasoning into closed-loop control code for tabletop manipulation, reducing the need for online inference in the compiled control path~\cite{lai2026toward}.
Human-facing standing roles must also accommodate spontaneous questions, goal revisions, refusals, and exchanges involving multiple people while execution continues.
In \sys{}, the runtime evaluates output leases, capability scopes, and admission checks outside model inference. Individual capabilities can invoke models when needed. System~1 handles live interaction and safety stops, and System~2 deliberates in response to relevant events.

We note four current limitations of the system:
\begin{enumerate}
    \item \textbf{Hardware actuation.}
    Kinematic walking and arm handover were tested in MuJoCo. Velocity-controlled locomotion and dexterous manipulation on physical platforms require low-level controllers that implement the existing capability contracts.

    \item \textbf{Multi-speaker attribution.}
    The current system associates faces with people over short time windows. Speaker attribution in dense crowds remains a limitation. Acoustic speaker diarization is a possible extension.

    \item \textbf{Task-cancellation forwarding.}
    In some trials, System~1 verbally acknowledged a task-cancellation request without forwarding it to System~2. The transcript watchdog detects this pattern and wakes System~2 to handle the request.

    \item \textbf{Comparative evaluation and sim-to-real transfer.}
    The full three-axis ReAct comparison is planned under the fixed simulation protocol in Section~\ref{sec:eval-abc}. Paired runs on physical robots are also needed to determine whether the relative rankings in simulation transfer to hardware.
\end{enumerate}

\subsection{Roadmap for Mobile Manipulation and Gated Physical Self-Improvement}
\label{sec:roadmap}

The roadmap uses the five runtime invariants as design constraints across three phases.

\begin{enumerate}
    \item \textbf{Phase 1. Live interaction and standing roles.}
    This work implements fault-isolated dual-rate orchestration, bounded event-sourced Context~OS, revocable output leases, and declarative Task Skills. It reports edge stress tests, foreground latency measurements, and controlled ablations. It also specifies the protocol for the planned non-paused comparison.

    \item \textbf{Phase 2. Mobile manipulation.}
    This phase would integrate VLA policies for grasping, pick-and-place, and handover, along with expressive motion generation on dual-arm platforms.
    Proposed \emph{Evidence Bundles} would extend physical-effect confirmation beyond audio playback to contact-rich actions. Candidate signals include tactile readings, gripper width, and visual evidence of a successful grasp.

    \item \textbf{Phase 3. Gated physical recursive self-improvement (RSI).}
    A deployed agent can be represented as \(A_t = (\theta, H_t)\), where \(\theta\) denotes frozen model weights and \(H_t\) denotes editable harness configuration. This configuration includes declarative task guidance, foreground directives, and Context~OS selection policies.
    Diagnostic events and replay of retained inputs would inform candidate updates~\cite{agrawal2025gepa,yang2026skillopt,wen2026roborsi,wang2026regenharness}.
    Before promotion, a candidate would have to satisfy the existing scope guardrails, pass the role's regression tests, and meet the criteria for comparison with the deployed configuration.
\end{enumerate}

\subsection{Conclusion}
\label{sec:conclusion}

Standing roles require robots to keep interacting while people revise requests and the environment changes during deliberation.
\sys{} addresses these demands with a fault-isolated dual-rate runtime. It combines bounded event-sourced context, revocable output leases, checks for stale decisions, and declarative skills with runtime-enforced guardrails.

On Jetson Orin, the bounded Context~OS configuration reduced end-of-run memory use under the accelerated 8\,h workload and recorded zero dropped events during the 2\,h real-time run.
In the matched live ET1 simulation comparison, the active-role condition had lower observed foreground p50 and p90 latency than the idle condition.
Real-robot replay and scripted ablations showed how retaining self-action provenance and providing task guidance affected behavior in the tested scenarios.
The fixed benchmark protocol provides a basis for a larger comparative evaluation. Mobile manipulation and gated physical self-improvement are planned extensions of the runtime.

\setlength{\bibsep}{4.5pt plus 0.5pt}

\bibliographystyle{plainnat}
\bibliography{references}

\end{document}